\documentclass[conference]{IEEEtran}
\IEEEoverridecommandlockouts
\usepackage{cite}
\usepackage{amsmath,amssymb,amsfonts}
\usepackage{graphicx}
\usepackage{booktabs}
\usepackage[hidelinks]{hyperref}

\makeatletter
\def\ps@IEEEtitlepagestyle{\def\@oddhead{\parbox{\textwidth}{\centering\footnotesize This work has been submitted to the IEEE for possible publication. Copyright may be transferred without notice.}}\def\@evenhead{}\def\@oddfoot{}\def\@evenfoot{}}
\makeatother
\begin{document}
\bstctlcite{IEEEexample:BSTcontrol}

\title{The Commitment Tail: Do In-Flight LLM Requests Need Rescue When an Edge Digital Twin Goes Stale?}

\author{\IEEEauthorblockN{Tharun Kumar Korine Palli\IEEEauthorrefmark{1} and Shilpa Golla\IEEEauthorrefmark{2}}
\IEEEauthorblockA{\IEEEauthorrefmark{1}Technologietransferzentrum Kitzingen (TTZ-KT),\\
Technische Hochschule W\"urzburg-Schweinfurt (THWS), Kitzingen, Germany\\
\IEEEauthorrefmark{2}Deggendorf Institute of Technology (DIT), Cham, Germany\\
tharunkumar.korinepalli@thws.de, shilpa.golla@stud.th-deg.de}}

\maketitle

\begin{abstract}
Roadside and edge GPUs can serve large language model (LLM) queries for vehicles and IoT devices, with a cloud GPU for overflow. A digital twin of the edge can decide which requests the edge admits. An admitted request holds the edge GPU for its whole decode, so when another job slows the GPU, rebuilding the twin repairs only later decisions. The requests already committed to the edge form what this paper calls the commitment tail. This paper (1) splits the extra service-level objective (SLO) misses after a slowdown into in-flight, detection-delay and recovery cohorts against a paired run without the slowdown, (2) adds a rescue that moves running edge requests to the cloud at each slowdown alarm, chosen by expected SLO gain per cloud dollar within a budget, and (3) evaluates both on three days of the Azure LLM inference trace with latency profiles measured on a laptop GPU, a server GPU slice and a cloud GPU. On the server edge, no request in flight at the slowdown gained an extra SLO miss in any of 18 runs, although up to 38 were in flight. At load 1, requests admitted before the slowdown alarm gained 18.8 extra misses per run, and edge requests still running at the alarm held only 3.4 of them, so the twin rescue moved no request at any budget. The twin rebuilt on alarms came within 0.8 points of cloud-only attainment at 9.8\% lower cost and beat greedy admission by 3.7 points in all eight seeds. On the laptop edge greedy matched it at 5\% lower cost.
\end{abstract}


\section{\textbf{Introduction}}

\begin{figure}[t]
\centering
\includegraphics{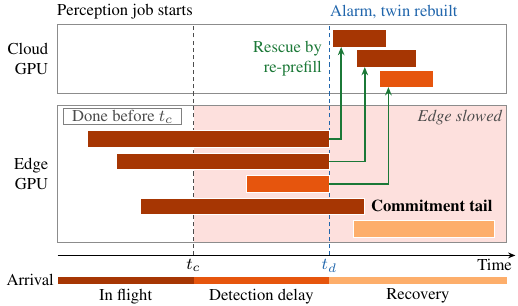}
\caption{The commitment tail: requests that already run on the edge when it slows down are not helped by rebuilding the twin. Each bar is one LLM request, from its arrival to its last token. At $t_c$ a perception job starts on the edge GPU and slows it down (red shading). At $t_d$ the change detector raises an alarm and the twin, which admits new requests, is rebuilt (blue). The bar color groups the requests by arrival time, as in the bottom strip. At $t_d$ the rescue moves some running requests to the cloud within a budget (green), and the others stay on the slowed edge. The hollow bar finished before $t_c$.}
\label{fig:teaser}
\end{figure}

Consider an edge GPU at a roadside unit that answers LLM queries from vehicles. With continuous batching \cite{orca,vllm}, an admitted request stays on this GPU until its last token. In the trace used here, the 99th percentile chat reply has 697 tokens, which at a time per output token (TPOT) of 0.1~s holds the GPU for about 70~s. At time $t_c$ in Fig.~\ref{fig:teaser}, a perception job starts on the same GPU. Every request that is decoding at $t_c$ slows down. Requests that arrive before the change detector of the edge's digital twin raises an alarm at $t_d$ are still admitted under the old twin. Between $t_c$ and $t_d$ the twin is out of sync with the edge. Rebuilding the twin at $t_d$ fixes neither group.

Such an edge GPU has little capacity \cite{mao2017mec}. Measurement studies \cite{edgefirst,ranedge} and a survey \cite{edgellmsurvey} find that the edge meets a tight latency budget only for some models and settings. LLM serving quality is judged by two service-level objectives (SLOs): the time to first token (TTFT) and the TPOT \cite{distserve}. A request meets its SLO only if both hold. A digital twin of the edge \cite{dtvsurvey} predicts how each admission choice affects the SLOs and decides which requests the edge takes. Recent work rebuilds such a twin when a change detector fires \cite{ndtdrift,opentwin}, which contains the damage for short tasks. Golla et al. studied SLA-aware offloading of generic IoT tasks between edge and cloud \cite{golla2026sla}, and this paper carries that question over to LLM requests.

\subsection{\textbf{Problem and research questions}}
The requests that are already committed to the edge when it changes form what this paper calls the commitment tail. To the best of the authors' knowledge, no twin or offloading work measures this tail. Work that moves running LLM requests reacts to load, memory pressure, mobility or server exit \cite{llumnix,pallas,edgeflow}, and none reacts to a stale twin. The paper asks three research questions. \textit{RQ1:} How much of the SLO deficit after an edge change comes from the commitment tail, and how does this share change with load? \textit{RQ2:} How much of this deficit can a rescue triggered by the change detector recover, and how does selection by SLO gain per cloud dollar compare with simpler rules? \textit{RQ3:} How close does a twin that is rebuilt on alarms come to an oracle twin, and at which load and SLO strictness does it beat a greedy admission rule?

\subsection{\textbf{Contributions}}
First, it splits the extra SLO misses after a change into in-flight, detection-delay and recovery cohorts by arrival time (Fig.~\ref{fig:teaser}), each against a paired run without the change (RQ1). Second, it adds a rescue that, at each slowdown alarm, moves running edge requests to the cloud by re-prefill and picks them by expected SLO gain per cloud dollar under a budget (RQ2). Third, it builds the twin as the occupation-measure linear program of a constrained Markov decision process \cite{altman}, rebuilt when ADWIN detects a change, and compares it with simpler policies in 602 simulated runs on two edges (RQ3). The results take a position. A twin that minimizes cloud cost keeps the edge lightly loaded, so its commitment tail stays empty. The detection delay adds about 19 extra misses per run at load 1, and a rescue at the alarm could recover at most 3.4 of them. The code, all parameters with their sources and a project page are public\footnote{\url{https://tharun-kumar-korinepalli.github.io/twin-llm-offloading/}}.

\section{\textbf{Related Work}}

\begin{figure*}[t]
\centering
\includegraphics{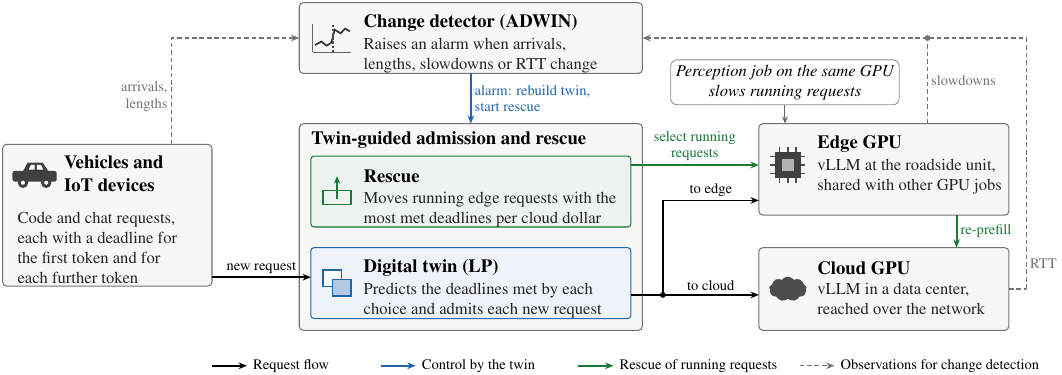}
\caption{Twin-guided admission with change-triggered rescue. A digital twin of the edge, solved as a linear program (LP), admits each new request to the edge or the cloud. A change detector (ADWIN) watches arrivals, lengths, slowdowns and the round-trip time (RTT) to the cloud. At a slowdown alarm the twin is rebuilt, and the rescue moves selected running requests to the cloud, which recomputes their prompt and generated tokens (re-prefill).}
\label{fig:system}
\end{figure*}

\subsection{\textbf{Edge-cloud LLM serving}}
PerLLM places requests on edge or cloud servers to meet deadlines at low energy \cite{perllm}. Edge-First measures small language models on edge devices and clusters and reports when inference must fall back to the cloud \cite{edgefirst}. A study on a 5G AI-RAN testbed finds that the model variant decides whether the edge meets a latency budget \cite{ranedge}. DiSCo splits serving between a device and a server and can migrate a stream at token level \cite{disco}. Rif'an et al. evaluate routing policies for LLM requests between cloud and edge under stale telemetry, including a calibrated SLO-risk policy \cite{rifan2026}. Apart from the stream migration of DiSCo, these works decide or measure where a new request runs. None of these works revisits running requests in response to an edge change.

\subsection{\textbf{Moving running requests}}
Llumnix migrates running requests between cloud instances to balance load and free memory \cite{llumnix}. STAR predicts the remaining output length from the hidden states of the model and moves decode requests between the decode instances of a disaggregated cluster \cite{star}. Ascendra predicts which requests will miss their SLOs and moves them to high-priority instances \cite{ascendra}. Zhang et al. move the KV caches of overloaded or disconnecting edge servers to other edge servers \cite{edgeflow}. Pallas \cite{pallas} and Lee et al. \cite{ctho} rebuild the KV cache of a request at the target base station before a handover by mixing re-prefill and transfer. Their trigger is load, memory pressure, predicted SLO risk or mobility. No work triggers a move from a stale twin or selects requests by SLO gain per cloud dollar.

\subsection{\textbf{Twins, drift and queue models}}
Twin-based offloading is studied for device-edge inference \cite{hu2024dtinference} and vehicular edge computing \cite{xie2024dtvec}, and Fan et al. offload C-V2X tasks under imperfect twin predictions \cite{fan2025imperfect}. A self-adaptive network twin retrains itself when a drift detector fires \cite{ndtdrift}, and OpenTwin approves a policy action only when the calibrated prediction of the twin lies in a safe region \cite{opentwin}. Queueing models of an LLM server are used to scale replicas against latency SLOs \cite{ramani2026}. Fox et al. treat flow admission at edge servers as a constrained Markov decision process \cite{fox2024}. The twin here joins a queueing model of the edge with the linear program of such processes \cite{altman}. Unlike these works, it also acts on running requests between a change and its repair.

\section{\textbf{System Model}}

\subsection{\textbf{Edge, cloud and workload}}

An edge GPU runs vLLM \cite{vllm} and serves requests of $K$ classes. Each class $k$ has a TTFT target $T_k$ and a TPOT target $D_k$. For a request $i$ with $g_i$ output tokens, $\mathrm{TPOT}_i = (t_i^{\mathrm{last}} - t_i^{\mathrm{first}})/(g_i - 1)$, as in DistServe \cite{distserve}. A request meets its SLO if $\mathrm{TTFT}_i \le T_{k}$ and, when $g_i > 1$, $\mathrm{TPOT}_i \le D_{k}$. The attainment $A_k$ of class $k$ is the share of its requests that meet the SLO, and the target is $A_k \ge \alpha$ with $\alpha = 0.9$ \cite{distserve}.

Let $m(t)$ be the number of requests on the edge. A request with prompt length $p$ admitted at level $m$ has a prefill time $P(p,m)\,\kappa_{\mathrm{pre}}\,\nu^{\mathrm{pre}}$. During decode, each request produces one token per $\tau(m)\,\kappa_{\mathrm{dec}}\,\nu^{\mathrm{dec}}$ seconds. The functions $P$ and $\tau$ are measured tables, $\nu^{\mathrm{pre}}$ and $\nu^{\mathrm{dec}}$ are drawn from the measured spread of repeated runs, and $\kappa_{\mathrm{pre}},\kappa_{\mathrm{dec}} \ge 1$ describe a slowdown of the edge. The KV cache holds $C$ tokens. As in vLLM, a request is admitted only if its prompt fits, and its cache use grows by one token per decode step. If the cache is full, vLLM preempts the most recently arrived running request \cite{vllm}. Here, that request is moved to the cloud. No output length is known when a request is admitted. Prefill time depends on $m$ because chunked prefill mixes a new prefill with the running decodes \cite{sarathi}. As an approximation of chunked prefill, the model runs one prefill at a time, lets new prefills wait in arrival order and pauses the running decodes for the prefill time alone, $P(p,0)\,\kappa_{\mathrm{pre}}\,\nu^{\mathrm{pre}}$.

The cloud runs the same model on a larger GPU, so both sites return answers of equal quality and the choice depends only on latency and cost. The cloud has measured tables $P_c$ and $\tau_c$, adds a round-trip time $r(t)$ and serves class $k$ at the operating concurrency $m_k^{\mathrm{op}} \ge 1$, the largest level at which class $k$ meets both of its targets with probability at least $\alpha$. For TPOT this must hold at every level up to it, with the measured TPOT and its pooled noise. For TTFT it must hold over the RTT log and the prompt lengths of class $k$ on the history day. A cloud request has a TTFT of $r + P_c(p,m_k^{\mathrm{op}})\,\nu_c^{\mathrm{pre}}$, a TPOT of $\tau_c(m_k^{\mathrm{op}})\,\nu_c^{\mathrm{dec}}$, where $\nu_c^{\mathrm{pre}}$ and $\nu_c^{\mathrm{dec}}$ come from the measured spread of the cloud, and a cost of
\begin{equation}
c_i = \beta\left(P_c(p_i,0) + (g_i-1)\,\frac{\tau_c(m_{k(i)}^{\mathrm{op}})}{m_{k(i)}^{\mathrm{op}}}\right),
\label{eq:cost}
\end{equation}
where $\beta$ is the GPU price per second and $k(i)$ the class of request $i$. Edge GPU time is not charged. The simulator multiplies this expected cost by the drawn noise.

\subsection{\textbf{Problem}}

Requests of class $k$ arrive at rate $\lambda_k$. At each arrival, a policy sends the request to the edge or to the cloud. The goal is to minimize the expected cloud cost per request subject to $A_k \ge \alpha$ for every class. If no policy reaches $\alpha$ for some class, the problem first maximizes the capped attainment $\sum_k \lambda_k \min(A_k,\alpha) / \sum_k \lambda_k$, a request-weighted form of the SLO attainment of DistServe \cite{distserve}, and then minimizes cost. Arrival rates, length mixes, $\kappa_{\mathrm{pre}}$, $\kappa_{\mathrm{dec}}$ and $r$ change over time, so the policy must be rebuilt when they change.

\section{\textbf{Twin, Change Detection and Rescue}}

Fig.~\ref{fig:system} shows the loop. The physical entity is the edge GPU and its queue, and the virtual model is the queueing model and linear program below. The change detector keeps the two in sync. The twin serves as a what-if model twice: it rates admission policies and the move of each running request.

\subsection{\textbf{Twin and admission policy}}

The twin describes the edge by the level $m \in \{0,\dots,L\}$. Hats denote estimates from the current window. A request of class $k$ that arrives at level $m$ has type $(k,e)$, where $e = 1$ if its mean prefill $P(p,m)\hat\kappa_{\mathrm{pre}}$ is within $T_k$. The share of class $k$ requests of each type, $q_{ke}(m)$, comes from the prompt lengths in the current window. The policy $a(m,k,e) \in [0,1]$ is the probability of edge admission. Departures follow continuous batching \cite{orca}, approximated as processor sharing \cite{kelly1979}. Unlike the simulator, it lets prefills overlap:
\begin{equation}
\mu(m) = \frac{m}{\bar P(m) + \bar G(m)\,\tau(m)\,\hat\kappa_{\mathrm{dec}}/(1-\rho)},
\label{eq:mu}
\end{equation}
where $\bar P(m)$ is the mean prefill time, including $\hat\kappa_{\mathrm{pre}}$, and $\bar G(m)$ the mean number of decode tokens of the requests admitted below level $m$. The share of time that the edge spends on prefill alone is $\rho$, the admitted rate times the mean of $P(p,0)\hat\kappa_{\mathrm{pre}}$, capped at 0.95, and decodes run only in the rest. The level is capped at $L = \min(M_\tau, M, \lfloor C/\bar t \rfloor)$, and no request is admitted at $L$. Here $M_\tau$ is defined as $m_k^{\mathrm{op}}$ but for the edge, with $\tau(m)\hat\kappa_{\mathrm{dec}}$ and the strictest $D_k$. $M$ is the largest measured level, and $\bar t$ is the mean token footprint of admitted requests. The cap keeps the mean footprint within the KV cache, and the twin does not model KV preemption.

With the stationary probability $y(m)$ and the occupation measure $u(m,k,e) = y(m)\,a(m,k,e)$, the level process satisfies, for $m = 0,\dots,L-1$, the cut equations
\begin{equation}
\sum_{k,e} \lambda_k\, q_{ke}(m)\, u(m,k,e) = \mu(m+1)\, y(m+1),
\label{eq:cut}
\end{equation}
together with $\sum_m y(m) = 1$ and $0 \le u \le y$. The attainment of class $k$ is linear in $(y,u)$:
\begin{equation}
\begin{split}
A_k = \sum_{m,e} q_{ke}(m)\big[&u(m,k,e)\,\big(\phi^{E}_{ke}(m) - \phi^{C}_{ke}(m)\big)\\
&+ y(m)\,\phi^{C}_{ke}(m)\big],
\end{split}
\label{eq:att}
\end{equation}
where $\phi^{E}$ and $\phi^{C}$ are the probabilities to meet the SLO on the edge and in the cloud. On the edge, the decode is taken to run at level $m+1$, the level right after admission, slowed by $1/(1-\rho)$. The wait for earlier prefills is zero with probability $1-\rho$ and otherwise exponential with mean $W/\rho$, where $W = \Lambda\,\overline{P^2}/(2(1-\rho))$ is the mean wait of an M/G/1 queue and $\Lambda$ the admitted rate. Both are computed from the measured noise distributions and the empirical RTT distribution in the window. The expected cloud cost is linear in the same variables. This gives an occupation-measure linear program \cite{altman}. The first stage maximizes the request-weighted capped attainment and the second minimizes cost at that attainment. Because $\mu$ in (\ref{eq:mu}) depends on the admitted mix, the program is solved in a fixed point that updates $\mu$, $\rho$ and $W$ from the last solution. The fixed point starts from each subset of admitted classes, and the twin model scores every visited policy and every threshold rule up to the same cap. The best one is kept, so the twin never prefers a policy that its own model rates worse than a threshold rule.

\subsection{\textbf{Change detection}}

The twin watches nine streams: interarrival times, the class mix, prompt and output lengths of each class, the observed edge prefill and decode slowdowns (measured over profile time, without prefill pauses), and the RTT of cloud requests. Each value is mapped to $[0,1]$ by the probability integral transform against a reference distribution. Interarrival times use an exponential distribution with the estimated rate, and the other continuous streams use the empirical distribution of their window. The class mix enters as the 0-1 indicator of the code class, and output lengths enter when a request completes. ADWIN \cite{adwin} watches each stream in its River implementation \cite{river}. All settings are the River defaults except the confidence, which is $\delta/9$ with the default $\delta = 0.002$ by the Bonferroni rule \cite{dunn1961}. An alarm on any stream rebuilds the twin, and an alarm on a slowdown stream also starts a rescue. Each parameter is then estimated from the samples after the last cut on its own streams, and each stream that raised the alarm restarts its detector with a new reference from these samples.

\subsection{\textbf{Rescue of running requests}}

At a slowdown alarm, the rebuilt twin looks at each decoding edge request $i$ that has already met its TTFT. Let $n_i$ be its generated tokens, $w_i$ the time since its first token and $D_i$ the TPOT target of its class. Its remaining length $R = g_i - n_i$ follows the empirical distribution of the output lengths of its class in the current window, conditioned on $g_i > n_i$, and $R = 1$ if no sample exceeds $n_i$. The scores take the level as fixed for the rest of the decode and leave out the noise and the factor $1/(1-\rho)$. With $\ell$ the level at the alarm, the request meets TPOT on the edge if
\begin{equation}
w_i + R\,\tau(\ell)\,\hat\kappa_{\mathrm{dec}} \le D_i\,(n_i - 1 + R).
\label{eq:stay}
\end{equation}
If it moves, the cloud re-prefills the prompt and the generated tokens, as in the recompute path of vLLM \cite{vllm}. With $\bar r$ the mean RTT in the window, this takes the stall $s_i = \bar r + P_c(p_i + n_i, m_{k(i)}^{\mathrm{op}})$, after which the request decodes at $\bar\tau_{c,i} = \tau_c(m_{k(i)}^{\mathrm{op}})$. It meets TPOT in the cloud if
\begin{equation}
w_i + s_i + (R-1)\,\bar\tau_{c,i} \le D_i\,(n_i - 1 + R).
\label{eq:move}
\end{equation}
Both conditions are linear in $R$, so their probabilities $\pi^S_i(\ell)$ and $\pi^M_i$ follow in closed form from the conditional length distribution. Moving request $i$ also lowers the level for the others. With $\mathcal{S}$ the candidates that still stay, its value at the current level $\ell$ is
\begin{equation}
v_i = \pi^M_i - \pi^S_i(\ell) + \sum_{j \in \mathcal{S}\setminus\{i\}} \big(\pi^S_j(\ell-1) - \pi^S_j(\ell)\big),
\label{eq:value}
\end{equation}
and its expected cost $\hat c_i$ follows (\ref{eq:cost}) with $p_i + n_i$ prompt tokens and $\mathbb{E}[R] - 1$ decode tokens. The rescue picks the request with the largest $v_i/\hat c_i$ among those with $v_i > 0$ whose cost fits the remaining budget, lowers $\ell$ by one, recomputes $v$ for the requests that remain, and repeats while the budget lasts. The budget of an alarm is a share $f$ of the expected cost of moving every candidate, so it needs no dollar amount. The twin rule stops early when no request has $v_i > 0$, so it can spend less than the cap. Two rules serve as baselines under the same budget cap. Rescue-all treats every candidate as worth moving and spends the budget from the lowest $\pi^S_i(\ell)$ upward. Rescue-risk moves only candidates whose TPOT at $R = \mathbb{E}[R]$ exceeds $D_i$, the least slack first.

\subsection{\textbf{Deficit by cohort}}

Let $t_c$ be the time of a change and $t_d$ the time at which the method first reacts to the slowdown. This is the first slowdown alarm for the ADWIN twin and greedy, the first rebuild for the periodic twin and $t_c$ for the oracle twin. Each run with a change is paired with a run of the same method, seed and workload without the change. Each request draws its noise and RTT once from the seed, so both runs see the same values for it. The extra misses of a request are then its misses with the change minus its misses without it. They are summed in three cohorts. The in-flight cohort holds requests that arrived before $t_c$ and were still running or waiting for prefill at $t_c$. The detection-delay cohort holds requests that arrived in $[t_c, t_d)$. The recovery cohort holds requests that arrived from $t_d$ until two hours after $t_c$, and $t_d$ is set to that end if no rebuild comes before it. The deficit of a cohort is its number of extra misses. A rescue at $t_d$ can only help requests that still run on the edge at $t_d$, so their extra misses bound what a rescue can recover directly.

\section{\textbf{Evaluation Setup}}

\subsection{\textbf{Workload}}
To the authors' knowledge no public trace of in-vehicle LLM queries exists, so the workload is the code and conversation files of the Azure LLM inference trace 2024 \cite{dynamollm}, which overlap from 12 to 16 May 2024 UTC with 34.1 million requests. Code requests map to the code completion SLO of DistServe ($T = 0.125$~s, $D = 0.2$~s) and conversation requests to its chatbot SLO for its smallest model ($T = 0.25$~s, $D = 0.1$~s) \cite{distserve}. The first day is a Sunday with 3.3 times less code traffic and 1.8 times less chat traffic than the mean weekday after it, which gives a natural drift. The first day serves as history and the next two as evaluation. During the history day, every method admits by the greedy rule below. The edge capacity is $1/(\bar P_0 + \bar G\,\tau(L)/L)$, with $\bar P_0$ the mean of $P(p,0)$ and $L$ from Section~IV for the trace mix. This capacity is 5.0 requests per second for the server edge. Each request is kept with a probability that sets the mean offered load to 0.5, 1 or 2 times this capacity. As in the SLO-scale sweeps of DistServe \cite{distserve}, both targets of each class are also scaled by 0.5, 1, 2 and 4.

\subsection{\textbf{Hardware and profiles}}
Two edge GPUs stand in for the GPU of a roadside unit. The laptop edge is an RTX 3000 Ada laptop GPU with 8~GB of memory and a 35~W power limit. The server edge is one 1g.24gb slice of an RTX PRO 6000 Blackwell GPU, made with Multi-Instance GPU (MIG) \cite{nvidiamig}, with a quarter of the GPU, 46 streaming multiprocessors and 24~GB. The cloud is a whole RTX PRO 6000, measured before the GPU was split, and both edges share it and the RTT log below. Unless stated, results are for the server edge. All sites run MiniCPM5-2B \cite{minicpm5}, a dense full-attention model, so the KV cache grows by one entry per token as the twin assumes. It runs on vLLM 0.34.0 with prefix caching off. The KV cache is fixed for each GPU (Table~\ref{tab:edges}), and vLLM may use 85\% of the edge memory. Prefill time is measured at the deciles of the trace prompt length and at the largest request, with ten repetitions, and TPOT at the same levels. The levels are the powers of two up to a top level $M$ set by the KV cache and the sequence limit of vLLM. The slowdown $(\kappa_{\mathrm{pre}},\kappa_{\mathrm{dec}})$ is the mean ratio of these times with and without a loop of $8192 \times 8192$ half-precision matrix multiplies on the same GPU or slice, which stands in for a co-located perception job. The RTT to the cloud is the TCP connect time from the lab in Kitzingen to the AWS Frankfurt endpoint, the nearest region that offers this GPU, logged once per second for 24 hours and replayed by time of day. The cloud price is 3.03 USD per GPU-hour, the median on-demand price of an RTX PRO 6000 across nine providers\footnote{\url{https://www.thundercompute.com/blog/nvidia-rtx-pro-6000-pricing}, checked on 20 Nov 2026.}. It scales the cost but changes no decision.

\subsection{\textbf{Methods}}
The static twin is built on the first day. The periodic twin is rebuilt at equal intervals, as often as the ADWIN twin with the same setting and seed. The ADWIN twin is rebuilt on alarms. The oracle twin is rebuilt at the alarm times of the ADWIN twin and at the change, from the true data of each interval. Greedy admits a request if it can meet its TTFT and the edge is below $M_\tau$, with $\kappa_{\mathrm{pre}}$ and $\kappa_{\mathrm{dec}}$ tracked by two ADWIN detectors. Edge first sends each request to the edge when it fits, and cloud only sends all of them to the cloud. Rescue is added to the ADWIN twin in three modes (twin, all, risk) at $f = 0.5$, and the twin mode also at $f = 0.25$ and $f = 1$. Four ablations at $f = 0.5$ isolate the parts of the twin rescue. Two twin-free rules move candidates in random order or newest first, the order in which vLLM preempts \cite{vllm}. One rule drops the freed-capacity sum from (\ref{eq:value}), and one uses the true remaining lengths. A seed sets the thinning of the trace, the draws of noise and RTT, and the start $t_c$ of the measured slowdown. It is drawn uniformly from one hour after the start of the evaluation period to two hours before its end, and the slowdown then lasts to the end. The main setting uses eight seeds and the sweeps five, and Table~\ref{tab:edges} uses ten on the laptop edge. Results are averages over the seeds with 95\% percentile bootstrap intervals \cite{efron1993}. Paired differences use the Wilcoxon signed-rank test \cite{wilcoxon1945} with the Holm correction within each setting \cite{holm1979}. With eight seeds the smallest two-sided $p$ is 0.008, and with five it is 0.0625, so the sweeps rely on their intervals.

\begin{table*}[t]
\caption{Results on the Two Edges}
\label{tab:edges}
\centering
\footnotesize
\begin{tabular}{@{}lrrrrrrrrr@{}}
\toprule
Edge & KV & $M$ & Req/s & In flight & Detection delay & ADWIN & + Twin rescue & + Twin-free rescue & Greedy \\
\midrule
Laptop (RTX 3000 Ada) & 15,051 & 6 & 1.5 & 0.0 & 5.3 & 88.7 & 88.7 & 88.7 & 88.8 \\
Server (PRO 6000 1g.24gb) & 278,012 & 129 & 5.0 & 0.0 & 23.1 & 88.3 & 88.3 & 88.3 & 84.6 \\
\bottomrule
\end{tabular}

\vspace{2pt}
\parbox{\textwidth}{\footnotesize Load 1, SLO scale 1, with edge slowdown. KV: KV cache in tokens. $M$: top level. Req/s: capacity. In flight and detection delay: cohort shares of the deficit of the ADWIN twin in percent. Other columns: capped attainment in percent. Rescues use $f = 0.5$, and twin-free is the better of random and newest first.}
\end{table*}

\begin{table}[t]
\caption{Results in the Main Setting}
\label{tab:main}
\centering
\footnotesize
\setlength{\tabcolsep}{3pt}
\begin{tabular}{@{}lcccc@{}}
\toprule
Method & Code (\%) & Chat (\%) & Capped att. (\%) & USD/1k \\
\midrule
Static twin & 81.7 & 68.8 & 73.9 & 0.0274 \\
Periodic twin & 87.4 & 88.6 & 88.1 & 0.0331 \\
ADWIN twin & 87.6 & 88.8 & 88.3 & 0.0333 \\
Oracle twin & 87.4 & 88.6 & 88.1 & 0.0331 \\
Greedy & 83.5 & 85.2 & 84.6 & 0.0278 \\
Edge first & 38.4 & 32.9 & 35.1 & 0.0156 \\
Cloud only & 87.6 & 91.0 & 89.1 & 0.0369 \\
ADWIN + any rescue$^{*}$ & 87.6 & 88.8 & 88.3 & 0.0333 \\
\bottomrule
\end{tabular}

\vspace{2pt}
\parbox{\linewidth}{\footnotesize Load 1, SLO scale 1, with edge slowdown, mean over 8 seeds. USD/1k: cloud cost per 1000 requests. The 95\% intervals of capped attainment are within $\pm 0.2$ points for twins and rescues, $\pm 4.6$ for static, $\pm 1.2$ for greedy and $\pm 4.5$ for edge first. $^{*}$Twin rescue at $f = 0.25$, 0.5 and 1, rescue-all and rescue-risk at $f = 0.5$, and the four ablations give the same values.}
\end{table}

\section{\textbf{Results}}

\subsection{\textbf{Profiles and validation}}
On the laptop edge, $M_\tau = M = 6$, and the co-located job slows prefill by $\kappa_{\mathrm{pre}} = $ 2.56 and decode by $\kappa_{\mathrm{dec}} = $ 2.74. The first hour at load 1 is simulated with a rule that admits every request up to $M_\tau$, and the edge requests are replayed on the real edge. The median relative error of the simulator is 6.1\% for TTFT and 4.2\% for TPOT. Checked in every run up to its next rebuild, the ADWIN twin on the server edge predicts attainment with a mean absolute error of 2.6 points for code and 2.4 points for chat, and cost with a relative error of 5.8\%.

\begin{figure}[t]
\centering
\includegraphics{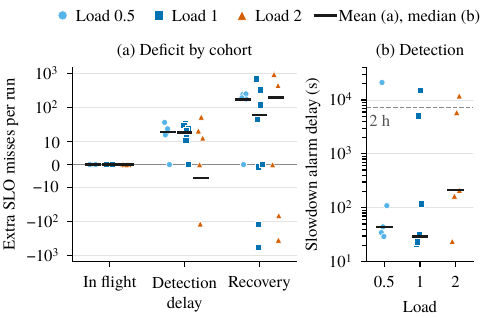}
\caption{The commitment tail of the ADWIN twin on the server edge, with one marker per run. (a) Extra SLO misses of each cohort against the paired run without the slowdown, on an axis that is linear between $-10$ and 10. A negative value means that the slowed run met more SLOs than its pair. If the slowdown alarm comes after the two-hour window, the whole window counts as detection delay. (b) Time from the slowdown to the first alarm on a slowdown stream. The dashed line marks two hours.}
\label{fig:decomp}
\end{figure}

\subsection{\textbf{RQ1: Size of the commitment tail}}
Fig.~\ref{fig:decomp}(a) shows the extra misses of each cohort in all 18 runs of the ADWIN twin with the slowdown. The in-flight cohort has no extra miss in any run, although 2 to 38 requests were in flight at $t_c$. At load 1 the twin sends only 19\% of the requests to the edge, and the few that run there at $t_c$ gain no extra miss. The detection-delay cohort adds a mean of 18.8 extra misses at load 1, 23\% of the summed deficit, against 28,000 to 70,000 requests in the two-hour window. The recovery cohort ranges from $-579$ to 702 at load 1, since the slowed run rebuilds its twin at other times than its pair. Fig.~\ref{fig:decomp}(b) shows that the slowdown alarm came after a median of 29~s at load 1. In 5 of the 18 runs it came after more than 80 minutes. There, alarms on other streams rebuilt the twin within 185~s, with the slowdown samples seen so far. The in-flight cohort is empty at every load, and at load 0.5 the detection delay holds 10\% of the deficit. The oracle twin, rebuilt at $t_c$, has no detection-delay cohort and no extra in-flight miss, yet its capped attainment is no higher than that of the ADWIN twin. A tail appears only when a policy fills the edge. Greedy sends 42\% of the requests to the edge at load 2, and there its in-flight cohort has 4.4 extra misses and its rescue bound is 31.

\subsection{\textbf{RQ2: Rescue of running requests}}
The twin rescue moved no request in any run at $f = 0.25$, 0.5 and 1, and rescue-risk moved none either. At each alarm the edge held few running requests, and the twin rated none of them as gaining from a move. Rescue-all and the two twin-free rules moved about one request per run, with a 99th percentile stall of 0.19~s. Their attainment and cost match the ADWIN twin, and paired tests against the twin rescue give $p \ge 0.62$. The ablations without the freed capacity and with the true remaining lengths also moved nothing. The rescue bound, the extra misses of edge requests still running at $t_d$, is only 3.4 per run on average. The true-length ablation also moved nothing, so the scores, which leave out noise and prefill pauses, likely rate them too low. At load 2 the twin rescue moved about one request in five runs. Without the slowdown no rescue moved a request, so false alarms cost nothing.

\subsection{\textbf{Across edge GPUs}}
Table~\ref{tab:edges} repeats the main setting on both edges. The laptop edge shows the same tail, with no in-flight miss and all rescues equal to the ADWIN twin. Greedy matches the twin there ($p = 0.49$) at 5\% lower cost, since with $M = 6$ the edge cannot hold enough requests to overload. On the server edge, greedy sends 48\% of the requests to the edge and loses 3.7 points. On a larger 2g.48gb slice, the twin rescue moved no request in three of four partial runs, and every rescue rule moved fewer than one in 100,000 requests.

\begin{figure}[t]
\centering
\includegraphics{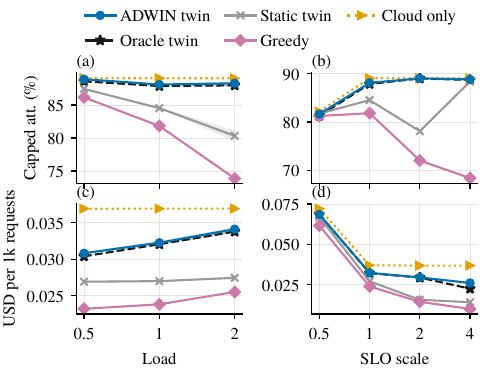}
\caption{Load and SLO-scale sweeps on the server edge without the slowdown. (a, b) Capped attainment. (c, d) Cloud cost per 1000 requests. Shaded bands give 95\% intervals.}
\label{fig:sweeps}
\end{figure}

\subsection{\textbf{RQ3: When the twin pays off}}
With the slowdown at load 1 (Table~\ref{tab:main}), the static twin keeps 43\% of the requests on the slowed edge and falls to 73.9\% capped attainment. The ADWIN twin reaches 88.3\%, and the periodic and oracle twins 88.1\%. Greedy reaches 84.6\%, and the ADWIN twin is ahead of it in all eight seeds ($p = 0.008$, 0.13 after the Holm correction). Without the slowdown the ADWIN twin reaches 88.1\% at 0.0323 USD/1k, so the slowdown costs it 3\% more cloud spend and no attainment. Cloud only reaches 89.1\%, since even the cloud reaches only 87.6\% for code, and the ADWIN twin stays 0.8 points below it at 9.8\% lower cost. Fig.~\ref{fig:sweeps} varies the load and the SLO scale without the slowdown. The gain of the ADWIN twin over greedy grows from 2.7 points at load 0.5 to 14.4 points at load 2, and to 20.4 points at SLO scale 4, because greedy fills the edge up to $M_\tau$ and its requests then miss. At SLO scale 0.5 no method reaches the target, all methods except edge first lie within one point, and greedy is the cheapest of them. At SLO scale 4 the oracle twin needs 14\% less cloud cost than the ADWIN twin at the same attainment.

\section{\textbf{Conclusion}}

A twin that minimizes cloud cost keeps the edge lightly loaded, so no request in flight at the change gained an extra SLO miss, and the extra misses came from the detection delay and from recovery (RQ1). A rescue therefore had almost nothing to move, and at load 1 the twin rescue moved no request at any budget (RQ2). The twin rebuilt on alarms beat greedy admission on the server edge, most at high load and loose SLOs, and matched it on the laptop edge (RQ3). Six limits apply. The simulator is replayed on real hardware for the laptop edge only and without a cloud, so the rescue is checked in simulation only. The rescue was not run on greedy at load 2, the one setting with a tail. The edges are a laptop GPU and one MIG slice of a data-center GPU that stand in for roadside units, and a larger 2g.48gb slice was only partly evaluated. The cloud has no queue, and the delay from device to edge is not modeled. ADWIN on the RTT stream fires often, so the twin is rebuilt about 1,300 times in two days at load 1 on the server edge.

\section*{AI Disclosure}
A large language model was used to improve the readability and flow of the language. The authors verified all content and take full responsibility for it.

\bibliographystyle{IEEEtran}
\bibliography{IEEEctl,refs}

\end{document}